\documentclass[sigconf,nonacm]{acmart}

\AtBeginDocument{%
  }

\setcopyright{none}
\renewcommand\footnotetextcopyrightpermission[1]{}
\usepackage{amsmath,amssymb,amsthm,bm,mathtools}
\usepackage{algorithm}
\usepackage[noend]{algorithmic}
\usepackage{booktabs}
\usepackage{multirow}
\usepackage{xcolor}
\usepackage{graphicx}
\usepackage{subcaption}
\usepackage{tikz}
\usetikzlibrary{arrows.meta,positioning,fit,calc}
\usepackage{placeins}
\usepackage{float}
\usepackage{dblfloatfix}
\usepackage{cuted}
\usepackage{enumitem}
\usepackage{threeparttable}
\usepackage{makecell}
\usepackage{hyperref}
\usepackage{xspace}

\newtheorem{theorem}{Theorem}
\newtheorem{lemma}[theorem]{Lemma}

\newcommand{\method}{\textsc{RADA}\xspace}

\begin{document}

\title{RADA: Residual-Aware Dual Adaptation for Online Traffic
Allocation in E-Commerce}

\author{Kaiyuan Liu}
\affiliation{%
  \institution{Taobao \& Tmall Group of Alibaba}
  \city{Hangzhou}
  \country{China}
}
\email{lky483256@alibaba-inc.com}

\author{Ying Song}
\affiliation{%
  \institution{Taobao \& Tmall Group of Alibaba}
  \city{Hangzhou}
  \country{China}
}
\email{qingxu.sy@taobao.com}

\author{Haiyang Dou}
\orcid{0000-0001-6185-5019}
\affiliation{%
  \institution{Taobao \& Tmall Group of Alibaba}
  \city{Hangzhou}
  \country{China}
}
\email{tuling.dhy@taobao.com}

\author{Yijing Wang}
\affiliation{%
  \institution{Taobao \& Tmall Group of Alibaba}
  \city{Hangzhou}
  \country{China}
}
\email{wyj325570@taobao.com}

\author{Jiatao Wu}
\affiliation{%
  \institution{Tsinghua University}
  \city{Beijing}
  \country{China}
}
\email{wjt22@mails.tsinghua.edu.cn}

\author{Yunxin Mao}
\affiliation{%
  \institution{National University of Defense Technology}
  \city{Changsha}
  \country{China}
}
\email{maoyunxin@nudt.edu.cn}

\author{Lu Chen}
\affiliation{%
  \institution{Taobao \& Tmall Group of Alibaba}
  \city{Hangzhou}
  \country{China}
}
\email{lu.chen@sjtu.edu.cn}

\author{Ziyue Yang}
\affiliation{%
  \institution{Taobao \& Tmall Group of Alibaba}
  \city{Hangzhou}
  \country{China}
}
\email{yzy491630@alibaba-inc.com}

\author{Minghong Xia}
\affiliation{%
  \institution{Taobao \& Tmall Group of Alibaba}
  \city{Hangzhou}
  \country{China}
}
\email{minghong.xmh@taobao.com}

\author{Yifan Wang}
\affiliation{%
  \institution{Taobao \& Tmall Group of Alibaba}
  \city{Hangzhou}
  \country{China}
}
\email{wangyifan.ivan@alibaba-inc.com}

\author{Fei Xiao}
\authornote{Corresponding author.}
\affiliation{%
  \institution{Taobao \& Tmall Group of Alibaba}
  \city{Hangzhou}
  \country{China}
}
\email{guren.xf@alibaba-inc.com}

\renewcommand{\shortauthors}{Liu et al.}

\begin{abstract}
Traffic steering in large-scale e-commerce can be formulated as an
online matching problem that minimizes platform-wide transaction-value
loss while satisfying periodic platform objectives, such as
new-product incubation and support for high-potential supply. Existing
approaches, however, often suffer from myopic request-level problem
formulations, high computational overhead, and limited foresight into
future fulfillment needs. These limitations become particularly
pronounced under traffic shifts caused by frequent promotions,
seasonality, and changing user trends. We propose \textbf{\method{}} (Residual-Aware Dual Adaptation), a lightweight
first-order dual-based framework that decouples request-time decisions
from periodic dual updates. The learned dual variables are interpreted
as the marginal costs of global constraints. \method{} extends
stochastic dual descent with adaptive preconditioning and a
residual-aware correction mechanism, enabling efficient
multi-constraint adaptation while preserving lightweight serving in
production. We provide theoretical guarantees on regret and constraint
satisfaction under a stochastic input model. Extensive offline replay evaluations across heterogeneous traffic
regimes, together with a large-scale online A/B test on Taobao,
demonstrate significant improvements. Compared with the production benchmark, \method{} achieves a \textbf{12.7\%} relative
increase in the target-supply paid-order share and a statistically
significant \textbf{0.13\%} increase in overall search GMV. The system has remained
deployed in production for nine months and has supported
traffic-steering campaigns across multiple business cycles, further
demonstrating its robustness and practical value at scale.
\end{abstract}




\maketitle

\section{Introduction}
\label{sec:introduction}

Large-scale e-commerce platforms rely on ranking systems to maximize
transaction efficiency at the request level. However, such local
optimization can conflict with cycle-level platform objectives, such as
incubating new products and supporting high-potential supply. These
items often have limited historical feedback and may therefore appear
less competitive than mature products, even when they have substantial
growth potential. This tension motivates traffic-steering mechanisms
that minimize platform-wide transaction-value loss while satisfying
periodic service targets and auxiliary business constraints
\cite{mehta2010online,agrawal2014dynamic,shah2017online,
li2020simple,balseiro2020dual}.

\begin{figure}[t]
    \centering
    \includegraphics[width=\columnwidth]
    {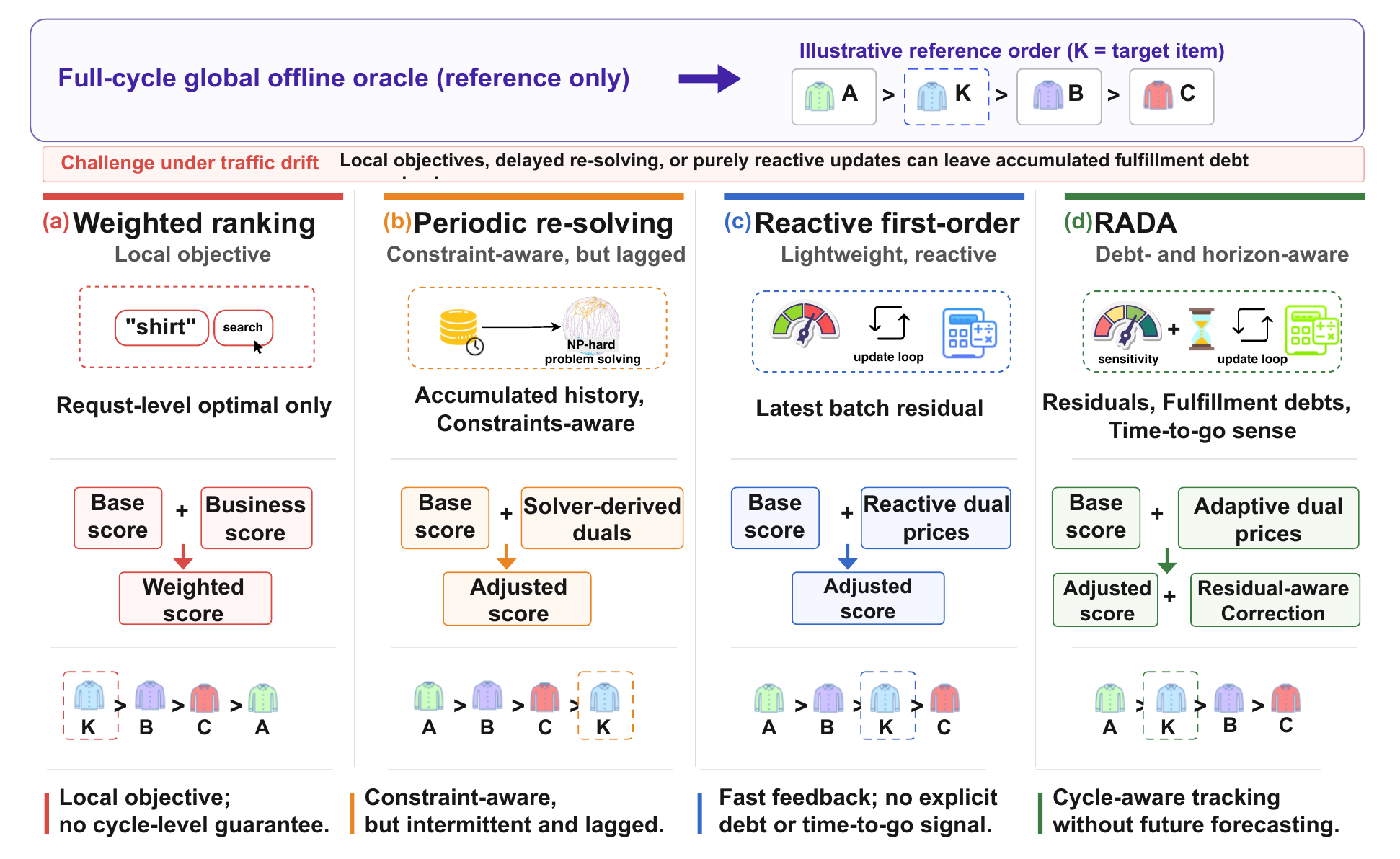}
    \caption{
    Conceptual comparison of representative traffic-steering paradigms
    under traffic drift. The upper panel presents a full-cycle global
    offline oracle as a reference. (a) Weighted ranking combines a base
    score with a fixed business-preference score and optimizes a local
    request-level objective without explicit cycle-level feedback.
    (b) Periodic re-solving uses accumulated historical observations
    and constraints to derive dual prices, but recalibrates them
    intermittently and with delay. (c) Reactive first-order learning
    updates dual prices after each batch using observed residuals, but
    does not explicitly represent accumulated fulfillment debt or
    time-to-go. (d) \method{} incorporates observed residuals,
    fulfillment debt, and time-to-go through adaptive dual
    updates and residual-aware correction, enabling cycle-aware tracking without future-traffic
    forecasting. The displayed item orders are illustrative.
    }
    \Description{
    The upper panel presents a full-cycle global offline oracle and an
    illustrative reference item order. Four lower panels compare
    weighted ranking, periodic re-solving, reactive first-order dual
    learning, and RADA in terms of their objectives, dual-price
    calibration mechanisms, and use of fulfillment debt and
    time-to-go.
    }
    \label{fig:intro-traffic-overview}
\end{figure}

Representative traffic-steering paradigms differ in their optimization
scope, calibration mechanism, and use of cycle-level feedback. These
differences are summarized in
Figure~\ref{fig:intro-traffic-overview}. The upper panel provides a
full-cycle global offline oracle as a reference, while the lower panels
contrast weighted ranking, periodic re-solving, reactive first-order
dual learning, and \method{}. Together, they illustrate how local
objectives, delayed recalibration, and purely reactive updates can leave
accumulated fulfillment debt under traffic drift.

Production ranking systems commonly combine predicted transaction
values with fixed or slowly calibrated business-preference scores
\cite{agarwal2018online}. Such scalarization is effective for expressing
request-level business priorities, but it does not explicitly optimize
or track the cycle-level constrained allocation objective studied in
this work. In particular, its preference weights are not derived as the
shadow prices of global constraints and therefore do not provide an
explicit mechanism for adapting the allocation policy to accumulated
fulfillment progress. Promoting target items on individual requests
does not by itself ensure that the desired allocation will be achieved
over the complete business cycle.

Periodic re-solving introduces global constraints more explicitly.
These approaches aggregate historical observations, construct an LP or
empirical dual problem, and periodically solve for allocation policies
or shadow prices
\cite{shah2017online,jasin2012re,jasin2015performance,
bumpensanti2020re}. However, recalibration occurs only at selected
solving epochs, so newly arriving observations cannot immediately
affect the deployed policy. Data aggregation, problem construction,
numerical optimization, validation, and parameter publication may also
be difficult to complete within a short production control interval
\cite{zhernov2020nodehopper}. Consequently, the deployed dual prices
can lag behind the evolving allocation state when traffic distributions
change.

Lightweight first-order dual learning avoids repeated empirical
re-solving by updating shadow prices directly from observed constraint
residuals through projected dual descent or mirror descent
\cite{li2020simple,balseiro2020dual}. The resulting prices represent the
marginal costs of global constraints and can be incorporated into
existing ranking scores through inexpensive score adjustments. Because
the dual state can be refreshed after every control batch, these methods
provide a production-compatible mechanism for rapidly incorporating
newly observed feedback.

Nevertheless, conventional first-order updates remain largely
reactive. The latest observed residual does not explicitly indicate how
much fulfillment debt has accumulated or how much time remains to
recover it. The same batch residual may therefore imply different
levels of urgency near the beginning and near the end of a business
cycle. Updates driven only by recent feedback may recover accumulated
under-delivery too slowly, particularly under traffic shifts caused by
promotions, seasonality, and changing user trends.

To address this gap, we propose \method{} (Residual-Aware Dual
Adaptation), a lightweight first-order dual-based framework for online
traffic allocation. \method{} preserves the score-based serving
interface of conventional dual learning, while enriching the update
signal with accumulated fulfillment debt and known cycle-level
information. Adaptive preconditioning handles heterogeneous
multi-constraint feedback, and residual-aware correction improves
cycle-level responsiveness without requiring repeated solver calls or
future-traffic forecasting.

Under a stochastic input model, we establish sublinear expected
signed-regret and endpoint-violation guarantees for the base dual
learner and quantify the additive term introduced by residual-aware
correction. We evaluate \method{} through offline multi-constraint
replay experiments across routine, promotional, and transition traffic,
together with large-scale production studies on Taobao. In a controlled 14-day online A/B test, \method{} achieves a 12.7\% relative increase in the target-supply
paid-order share and a statistically significant 0.13\% increase in
overall search GMV relative to the production benchmark. The system has remained deployed in production for
nine months and has supported traffic-steering campaigns across multiple
business cycles.

Our main contributions are summarized as follows.

\begin{itemize}[
    leftmargin=1.2em,
    topsep=0.25em,
    itemsep=0.35em,
    parsep=0pt,
    partopsep=0pt
]

\item \textbf{An adaptive first-order dual-based framework for
multi-constraint online allocation.}
We propose a first-order dual-based framework that combines adaptive
preconditioning with residual-aware correction. Compared with reactive
dual updates, \method{} explicitly incorporates accumulated fulfillment
deviations and cycle-level information, without relying on repeated
empirical re-solving.

\item \textbf{Theoretical guarantees under stochastic inputs.}
We establish sublinear expected signed-regret and endpoint-violation
guarantees for the base dual learner and quantify the additive term
introduced by residual-aware correction.

\item \textbf{Empirical validation under multiple constraints and
traffic shifts.}
We evaluate \method{} through offline replay experiments across routine,
promotional, and transition traffic, together with large-scale online
A/B testing and nine months of production deployment. The results
demonstrate accurate target tracking, responsive post-shift recovery,
and practical effectiveness across multiple business cycles.

\end{itemize}
\section{Related Work}
\label{sec:related}

Following the problem positioning in
Section~\ref{sec:introduction}, this work focuses on lightweight
dual-based first-order methods for cycle-level traffic allocation.
These methods use shadow prices to translate global constraints into
request-level score adjustments, but differ in how prices are
recalibrated, how historical constraint errors are represented, and
whether the remaining target and cycle length enter the update.
Related constrained-ranking and industrial systems have demonstrated
the practicality of incorporating optimization and dual signals into
large-scale online decision pipelines
\cite{shah2017online,agarwal2018online,zhernov2020nodehopper,
huang2016online,yan2020ads,li2025beyond}.
Table~\ref{tab:method-mechanism-comparison} summarizes the main
mechanism-level distinctions considered in this section.

\begin{table}[t]
\centering
\caption{
Mechanism-level comparison of representative traffic-allocation
approaches.
}
\label{tab:method-mechanism-comparison}

\footnotesize
\setlength{\tabcolsep}{1.5pt}
\renewcommand{\arraystretch}{1.10}

\begin{tabular*}{\columnwidth}{
@{\extracolsep{\fill}}
lcccc
@{}
}
\toprule
\textbf{Method}
&
\textbf{Re-solving}
&
\shortstack{\textbf{Online}\\\textbf{update}}
&
\shortstack{\textbf{Error}\\\textbf{memory}}
&
\textbf{Residual-to-go}
\\
\midrule

Static Dual
& -- & -- & -- & -- \\

Projected DG~\cite{li2020simple}
& -- & \checkmark & -- & -- \\

Decoupled DG~\cite{gao2026beyond}
& -- & \checkmark & -- & -- \\

Lyapunov DPP~\cite{neely2010stochastic}
& -- & \checkmark & \checkmark & -- \\

Dual-Based PID~\cite{balseiro2022analysis}
& -- & \checkmark & \checkmark & -- \\

Re-solving OPD~\cite{jasin2012re,bumpensanti2020re}
& \checkmark & -- & -- & \checkmark \\

\textbf{\method{} (Ours)}
& -- & \checkmark & \checkmark & \checkmark \\

\bottomrule
\end{tabular*}

\vspace{0.15em}

\parbox{\columnwidth}{
\scriptsize
\emph{Notes.}
Static Dual denotes allocation with fixed dual prices throughout the
business cycle;
DG denotes dual gradient;
DPP denotes Lyapunov drift-plus-penalty;
PID denotes dual-based proportional--integral--derivative control;
OPD denotes online primal--dual; and
RADA denotes Residual-Aware Dual Adaptation.
``Re-solving'' indicates periodic solution of an empirical LP or dual
problem.
``Online update'' indicates a feedback-based state update using newly
observed information.
``Error memory'' denotes an explicit queue, integral, or
fulfillment-debt state beyond the current dual iterate.
``Residual-to-go'' denotes explicit use of the outstanding target or
resource together with the remaining cycle length.
Re-solving OPD is the solver-based per-batch re-solving baseline defined
in the experimental setup rather than a verbatim implementation of a
single published algorithm. It recomputes the dual prices through a
numerical solver and does not apply a first-order feedback update between
solver calls.
}
\end{table}

\paragraph{Solver-based recalibration.}
Classical re-solving methods periodically reconstruct a deterministic
LP or empirical dual problem using accumulated observations, updated
demand estimates, and remaining resources
\cite{agrawal2014dynamic,jasin2012re,jasin2015performance,
bumpensanti2020re}.
Such recalibration explicitly represents the residual allocation
problem and can incorporate remaining-resource and time-to-go
information. However, policy updates remain tied to selected
re-solving epochs and require repeated empirical optimization.

More recent approaches reduce the cost or frequency of complete
re-optimization. Adaptive re-solving updates resource constraints and
uses approximate empirical-dual solutions
\cite{ma2025optimal}, while Wait-Less combines periodic LP re-solving
with a first-order update operating between consecutive solves
\cite{sun2024wait}. These approaches improve responsiveness but retain
a solver-based calibration path.

\paragraph{Lightweight first-order dual learning.}
A complementary direction avoids frequent empirical re-solving by
updating shadow prices directly from observed constraint feedback.
Li, Sun, and Ye~\cite{li2020simple} propose a one-pass projected
stochastic subgradient method in the dual space, providing the basis
for Projected Dual Gradient. Balseiro, Lu, and
Mirrokni~\cite{balseiro2020dual} develop a dual mirror-descent
framework for stochastic online allocation. Li and
Ye~\cite{li2022online} establish dual-price convergence results and
propose action-history-dependent learning, while Gao et
al.~\cite{gao2026beyond} decouple dual learning from online
decision-making. Regularized online allocation further extends this
line to nonseparable allocation objectives, including fairness
\cite{balseiro2021regularized}.

These methods provide frequent and inexpensive price updates without
repeatedly solving an empirical allocation problem. Their
representative updates are nevertheless constructed primarily from
observed dual residuals or stochastic gradients. Although the current
dual iterate implicitly aggregates previous feedback, it does not
necessarily maintain a separate fulfillment-debt state or specify how
an outstanding deficit should be recovered before a finite cycle ends.

\paragraph{Related feedback and adaptation variants.}
Lyapunov drift-plus-penalty (DPP) maintains virtual queues that
accumulate constraint imbalance and coordinate time-average objectives
and constraints~\cite{neely2010stochastic}. Dual-based PID control
combines proportional, integral, and derivative feedback and can be
interpreted through convolutional mirror descent
\cite{balseiro2022analysis}. Both mechanisms retain explicit
historical-error information beyond the current residual and are
therefore closely related to residual-aware dual updates.

A related theoretical line studies online convex optimization with
long-term constraints, where regret and cumulative constraint
violation must be jointly controlled
\cite{mahdavi2012trading,yi2021regret}. These results provide general
foundations for long-horizon feasibility, but do not specialize the
update to an outstanding fulfillment target with a declared cycle
endpoint.

More broadly, non-stationary stochastic optimization and online
learning characterize changing environments through variation budgets,
dynamic regret, adaptive regret, and comparator path length
\cite{besbes2015non,zhao2022efficient,zhao2024adaptivity}.
For dynamic online matching, PDOA permits time-varying comparator dual
prices and bounds dynamic regret through the path length of the
dual-price sequence~\cite{zhou2021primal}. These studies address
environmental variation and dynamic tracking, whereas our setting
additionally requires accumulated under-delivery to be recovered before
a known cycle endpoint.

\paragraph{Residual-aware dual adaptation.}
The preceding mechanisms provide complementary capabilities:
re-solving explicitly recalibrates the remaining allocation problem,
first-order dual learning enables lightweight feedback updates, and
DPP or PID introduces explicit historical-error memory. Error memory
alone, however, does not determine the correction required over a
finite remaining cycle. For the same accumulated deficit, the
appropriate update can differ substantially depending on the
outstanding target and the remaining time-to-go.

Adaptive optimizers provide an orthogonal mechanism for scaling noisy
and heterogeneous dual gradients. Adam maintains moving estimates of
the first and second moments~\cite{kingma2015method}, whereas AMSGrad
introduces a nondecreasing max-memory second-moment state to address
the convergence issue of Adam-type updates
\cite{reddi2019convergence}. These optimizers determine how dual
gradients are preconditioned, but do not themselves encode a
finite-cycle fulfillment requirement.

\method{} combines AMSGrad-style adaptive dual preconditioning with an
explicit fulfillment-debt state and a residual-to-go correction based
on the remaining cycle length. It therefore preserves the lightweight
online updates of first-order dual learning while adding finite-cycle
awareness. The correction uses observed fulfillment history and known
cycle requirements without observing or forecasting future traffic.
\section{Methodology}
\label{sec:method}

\subsection{Problem Formulation}
\label{sec:problem}

Consider the requests realized in one business cycle,
indexed by $i\in\mathcal I$. For request $i$, the existing
generator--evaluator pipeline provides a target-supply candidate set
$\mathcal J_i$. Candidate $j\in\mathcal J_i$ has a predicted
GMV-loss attribution $c_{ij}\ge0$, a predicted pCTCVR contribution
$r_{ij}$, and a discount-bucket label
$z_{ij}\in\{1,\ldots,D+1\}$.

Let $x_{ij}\in\{0,1\}$ indicate whether candidate $j$ occupies one of
the at most $K$ positions controlled by the allocation layer. The
request-level feasible set is
\begin{equation}
    \mathcal X_i
    =
    \left\{
    \boldsymbol x_i\in\{0,1\}^{|\mathcal J_i|}:
    \boldsymbol 1^\top\boldsymbol x_i\le K
    \right\}.
    \label{eq:request-feasible-set}
\end{equation}
Unselected positions are filled by the original ranking pipeline.

Let $\boldsymbol c_i=(c_{ij})_{j\in\mathcal J_i}$, and let
$\boldsymbol A_i$ contain the global-constraint coefficients of the
candidates in $\mathcal J_i$. The ex-post benchmark is
\begin{equation}
\begin{aligned}
\min_{\{\boldsymbol x_i\}}
\quad&
\sum_{i\in\mathcal I}
\boldsymbol c_i^\top\boldsymbol x_i
\\
\text{s.t.}\quad&
\sum_{i\in\mathcal I}
\boldsymbol A_i\boldsymbol x_i
\le
\boldsymbol b,
\\
&
\boldsymbol x_i\in\mathcal X_i,
\quad i\in\mathcal I.
\end{aligned}
\label{eq:generic-primal}
\end{equation}
We assume that the declared business targets make this benchmark
feasible.

\paragraph{Supply-oriented service target.}

Let $B$ be the target-supply pCTCVR delivered by the original ranking
through the controlled positions, and let $\kappa>1$ be the target
multiplier. We require
\begin{equation}
    \sum_{i\in\mathcal I}
    \sum_{j\in\mathcal J_i}
    r_{ij}x_{ij}
    \ge
    b^{\mathrm{SL}},
    \qquad
    b^{\mathrm{SL}}=\kappa B.
    \label{eq:service-level-constraint}
\end{equation}

\paragraph{Adjacent-discount uplift guardrails.}

For bucket $b$, let $A_b>0$ be its frozen per-batch reference and let
$\bar A_b=HA_b$, where $H$ is the number of control batches. Define
\begin{equation}
    N_b(\boldsymbol x)
    =
    \sum_{i\in\mathcal I}
    \sum_{j\in\mathcal J_i}
    r_{ij}\mathbf 1\{z_{ij}=b\}x_{ij},
    \label{eq:cycle-bucket-delivery}
\end{equation}
and
\begin{equation}
    u_b
    =
    \frac{N_b-\bar A_b}{\bar A_b}.
    \label{eq:relative-bucket-uplift}
\end{equation}
For each adjacent pair $(d,d+1)$, we impose
\begin{equation}
    u_d
\le
\chi_d u_{d+1},
\qquad
0<\chi_d\le1.
    \label{eq:relative-uplift-guardrail}
\end{equation}
In the production configuration, we use a common price-slope
parameter $\chi_d=\chi$ across adjacent bucket pairs. We set
$\chi=0.95$ in the main experiments and vary it from $0.90$ to
$0.99$ in the sensitivity analysis. We refer to $\chi$ as the
\emph{price-slope parameter}.
Let
\begin{equation}
\begin{aligned}
    \beta_d
    &=
    \chi_d\frac{A_d}{A_{d+1}},
    \\
    C_d
    &=
    (1-\chi_d)A_d,
\end{aligned}
\label{eq:discount-calibration}
\end{equation}
and define
\begin{equation}
    h_{ij}^{(d)}
    =
    r_{ij}
    \left[
    \mathbf 1\{z_{ij}=d\}
    -
    \beta_d\mathbf 1\{z_{ij}=d+1\}
    \right].
    \label{eq:signed-discount-contribution}
\end{equation}
Then \eqref{eq:relative-uplift-guardrail} is equivalent to
\begin{equation}
    \sum_{i\in\mathcal I}
    \sum_{j\in\mathcal J_i}
    h_{ij}^{(d)}x_{ij}
    \le
    HC_d,
    \quad d=1,\ldots,D.
    \label{eq:discount-constraints}
\end{equation}
A pair is omitted when either calibration reference is zero.

The generic coefficients are therefore
\begin{equation}
\begin{aligned}
    \boldsymbol a_{ij}
    &=
    \big(
    -r_{ij},
    h_{ij}^{(1)},
    \ldots,
    h_{ij}^{(D)}
    \big)^\top,
    \\
    \boldsymbol b
    &=
    \big(
    -b^{\mathrm{SL}},
    HC_1,
    \ldots,
    HC_D
    \big)^\top.
\end{aligned}
\label{eq:business-resource-vector}
\end{equation}

\subsection{Shadow-Price Serving and Dual Updates}
\label{sec:dual-serving}

Requests are grouped into $H$ control batches. During batch $t$, the
dual state is frozen, while every request decision remains online.

Let $\mathcal I_t$ be the requests in batch $t$, let $B_t$ be the
original-ranking delivery through the controlled positions, and define
\begin{equation}
    \widehat q_t
    =
    \sum_{i\in\mathcal I_t}
    \sum_{j\in\mathcal J_i}
    r_{ij}x_{ij},
    \qquad
    q_t=\kappa B_t.
    \label{eq:batch-selected-delivery}
\end{equation}
Let $N_{b,t}$ be the selected contribution of bucket $b$. The batch
residuals are
\begin{equation}
\begin{aligned}
    g_t^\lambda
    &=
    q_t-\widehat q_t,
    \\
    g_t^{\nu_d}
    &=
    N_{d,t}
    -
    \beta_dN_{d+1,t}
    -
    C_d.
\end{aligned}
\label{eq:batch-residuals}
\end{equation}
Positive residuals increase the corresponding shadow prices.

Replacing $\mathcal X_i$ by its convex hull gives an LP relaxation.
For a multiplier vector
\[
    \boldsymbol\mu
    =
    (\lambda,\nu_1,\ldots,\nu_D)^\top
    \ge\boldsymbol0,
\]
the Lagrangian decomposes over requests:
\begin{equation}
\begin{aligned}
    \mathcal L(\boldsymbol x,\boldsymbol\mu)
    =
    -\boldsymbol\mu^\top\boldsymbol b
    +
    \sum_{i\in\mathcal I}
    \big(
    \boldsymbol c_i
    +
    \boldsymbol A_i^\top\boldsymbol\mu
    \big)^\top
    \boldsymbol x_i.
\end{aligned}
\label{eq:business-lagrangian}
\end{equation}
Thus, under the deployed state
$\boldsymbol\mu_t=(\lambda_t,\nu_{1,t},\ldots,\nu_{D,t})^\top$,
candidate $j$ receives the score
\begin{equation}
    s_{ij,t}
    =
    \lambda_t r_{ij}
    -
    c_{ij}
    -
    \sum_{d=1}^{D}
    \nu_{d,t}h_{ij}^{(d)}.
    \label{eq:serving-score}
\end{equation}
The allocation layer selects up to $K$ candidates with the largest
positive scores. Each candidate affects at most two adjacent-bucket
guardrails, so its score adjustment requires $O(1)$ arithmetic.

Collect the residuals as
\begin{equation}
    \boldsymbol g_t
    =
    \big(
    g_t^\lambda,
    g_t^{\nu_1},
    \ldots,
    g_t^{\nu_D}
    \big)^\top.
    \label{eq:raw-residual-vector}
\end{equation}
For coordinate $k$, the base learner maintains
\begin{equation}
\begin{aligned}
    m_{k,t}
    &=
    \beta_{1,k}m_{k,t-1}
    +
    (1-\beta_{1,k})g_{k,t},
    \\
    v_{k,t}
    &=
    \beta_{2,k}v_{k,t-1}
    +
    (1-\beta_{2,k})g_{k,t}^2,
    \\
    \bar v_{k,t}
    &=
    \max\{\bar v_{k,t-1},v_{k,t}\}.
\end{aligned}
\label{eq:base-moments}
\end{equation}
With
\begin{equation}
\begin{aligned}
    \widehat m_{k,t}
    &=
    \frac{m_{k,t}}{1-\beta_{1,k}^{t}},
    \\
    \widehat v_{k,t}
    &=
    \frac{\bar v_{k,t}}{1-\beta_{2,k}^{t}},
\end{aligned}
\label{eq:base-bias-correction}
\end{equation}
the production update is
\begin{equation}
    \mu_{k,t+1}
    =
    \Pi_{[0,\mu_{k,\max}]}
    \left(
    \mu_{k,t}
    +
    \eta_k
    \frac{\widehat m_{k,t}}
    {\sqrt{\widehat v_{k,t}}+\varepsilon}
    \right).
    \label{eq:base-dual-update}
\end{equation}
This AMSGrad-style preconditioner maintains independent first- and
second-moment states for every dual coordinate. Because the primary
fulfillment residual and the auxiliary discount-monotonicity residuals
have different magnitudes and operational meanings, we use separate
learning-rate groups for the primary coordinate $\lambda$ and the
auxiliary coordinates $\boldsymbol{\nu}$. All coordinates retain their
own AMSGrad moment states and projection bounds. We refer to this design
as \emph{group-wise scaling}. The ``w/o group-wise scaling'' ablation
replaces the separate primary and auxiliary learning-rate groups with
one shared update scale while retaining the remaining \method{} components.

\subsection{Residual-Aware Dual Adaptation}
\label{sec:rada}

A small current residual does not imply that the cycle-level target is
on track, because fulfillment debt may have accumulated earlier.
\method{} therefore augments the primary residual with
\begin{equation}
\begin{aligned}
    R_{t-1}
    &=
    \sum_{\tau=1}^{t-1}
    g_\tau^\lambda,
    \qquad
    R_0=0,
    \\
    \rho_t
    &=
    w_t
    \operatorname{clip}
    \left(
    \frac{R_{t-1}}{\max\{1,H-t\}},
    -\gamma q_t,
    \gamma q_t
    \right),
    \\
    \widetilde g_t^\lambda
    &=
    g_t^\lambda+\rho_t.
\end{aligned}
\label{eq:rada-residual-correction}
\end{equation}
Only the primary coordinate is corrected:
\begin{equation}
    \widetilde{\boldsymbol g}_t
    =
    \big(
    \widetilde g_t^\lambda,
    g_t^{\nu_1},
    \ldots,
    g_t^{\nu_D}
    \big)^\top.
    \label{eq:rada-corrected-vector}
\end{equation}
For the complete \method{} update,
$\widetilde g_{k,t}$ replaces $g_{k,t}$ in
\eqref{eq:base-moments}. Only the primary coordinate differs from
the base learner:
$\widetilde g_t^\lambda=g_t^\lambda+\rho_t$, while all auxiliary
coordinates continue to use their raw residuals.
The correction is computed after batch $t$ and affects only the state
deployed in batch $t+1$.

Define the total correction magnitude
\begin{equation}
    W_T
    =
    \sum_{t=1}^{T}|\rho_t|.
    \label{eq:rada-total-magnitude}
\end{equation}

\subsection{Theoretical Guarantees}
\label{sec:theory}

We analyze the core dual-learning mechanism under a canonical
stochastic packing specialization with bounded i.i.d.\ arrivals,
nonnegative packing coefficients, predictable threshold decisions,
and a shared decaying learning rate
$\alpha_t=\alpha/\sqrt t$. The complete recursion and all proofs are
given in Appendix~\ref{app:rada-proof}.

Let
\begin{equation}
    V_T
    =
    \left\|
    \left[
    \sum_{t=1}^{T}
    \boldsymbol a_tx_t
    -
    T\boldsymbol d
    \right]_+
    \right\|_2
    \label{eq:canonical-violation-main}
\end{equation}
denote the endpoint cumulative violation, and let
\[
    \operatorname{Reg}_T
    =
    \mathbb E[
    \operatorname{OPT}_T-\operatorname{REW}_T
    ]
\]
be expected signed regret.

\begin{theorem}[Base learner]
\label{thm:base-dual-main}
Under the canonical stochastic specialization analyzed in
Appendix~\ref{app:rada-proof}, there exists an explicit
$B_T(G)=O(\sqrt T)$ such that
\begin{equation}
\begin{aligned}
    \mathbb E[V_T]
    &\le
    \frac{B_T(G)}{\xi},
    \\
    -\frac{P}{\xi}B_T(G)
    &\le
    \operatorname{Reg}_T
    \le
    B_T(G),
\end{aligned}
\label{eq:base-main-bound}
\end{equation}
where $P=\bar r/d_{\min}$ and the dual cap satisfies
$\Lambda\ge P+\xi$.
\end{theorem}

\begin{theorem}[\method{} transfer bound]
\label{thm:rada-main}
Suppose the corrected residual is uniformly bounded and enters the
post-decision update as
\[
    \widetilde{\boldsymbol g}_t
    =
    \boldsymbol g_t+\rho_t\boldsymbol e_\lambda.
\]
Let
\[
    \Phi_T
    =
    B_T(G)+\Lambda\,\mathbb E[W_T].
\]
Then
\begin{equation}
\begin{aligned}
    \mathbb E[V_T]
    &\le
    \frac{\Phi_T}{\xi},
    \\
    -\frac{P}{\xi}\Phi_T
    &\le
    \operatorname{Reg}_T
    \le
    \Phi_T.
\end{aligned}
\label{eq:rada-main-bound}
\end{equation}
Hence the guarantees remain sublinear when
$\mathbb E[W_T]=o(T)$ and remain $O(\sqrt T)$ when
$\mathbb E[W_T]=O(\sqrt T)$.
\end{theorem}

The theorems concern the canonical stationary packing specialization,
rather than the full production configuration with signed auxiliary
coefficients, non-i.i.d.\ traffic, and coordinate-specific fixed-step
hyperparameters.

Clipping gives
\begin{equation}
    W_T
    \le
    \gamma\bar q
    \sum_{t=1}^{T}|w_t|
    \qquad
    \text{when }q_t\le\bar q.
    \label{eq:rada-weight-bound}
\end{equation}
Thus, $w_t=w_0/\sqrt T$ or $w_t=w_0/\sqrt t$ gives
$W_T=O(\sqrt T)$.

\subsection{Complexity}
\label{sec:workflow}

The request-time path performs only additive score adjustment and
Top-$K$ selection. For
$n_i=|\mathcal J_i|$ candidates, score construction costs $O(n_i)$,
and maintaining the largest $K$ positive scores costs
$O(n_i\log K)$. Dual learning is performed after batch aggregation,
requires $O(D)$ state variables and arithmetic operations per update, and introduces no
request-time solver calls or additional model inference.
\section{Experiments}
\label{sec:experiments}

\subsection{Experimental Setup}
\label{sec:experimental-setup}

Our experiments evaluate \method{} from four complementary
perspectives. First, we compare its overall allocation quality and
deployment feasibility with representative online allocation methods
across routine, promotion, and transition traffic. Second, we examine
trajectory-level target tracking and dual-state behavior under traffic
shifts. Third, we use updater-design and component ablations, together
with sensitivity analysis, to identify the source and robustness of the
observed gains. Finally, we conduct a randomized online A/B test to
evaluate the resulting target-supply and business impact.

The offline replay covers four representative traffic regimes: D1
routine traffic, D2 routine-to-promotion transition, D3 promotion-core
traffic, and D4 promotion-to-routine transition. The primary evaluation
uses the production multi-constraint setting with one supply-oriented
delivery target and six long-term monotonicity guardrails across discount
buckets. A
contiguous 600K-request segment from D2 is used for controlled ablation
and sensitivity studies.

D1 and D3 represent relatively stable routine and promotion-core
traffic. D2 and D4 contain explicit distribution shifts and serve as
empirical stress tests beyond the stationary theoretical setting. Their
results provide evidence of practical drift recovery rather than a
formal non-stationary regret guarantee.

The replay is model-based rather than an inverse-propensity-based offline
policy evaluation. All methods receive the same request stream,
candidate sets, serving-time pCTCVR predictions, and predicted GMV-loss
attributions. This controlled setup isolates differences among
allocation and dual-update rules, but it does not identify the causal
user response to a changed ranking policy. We therefore use the
randomized online A/B test as the primary evidence of business
impact.

\paragraph{Metrics.}
Because the allocation problem jointly involves target fulfillment,
auxiliary feasibility, marketplace efficiency, dynamic recovery, and
system latency, we use outcome, process, and system metrics.
\begin{itemize}[leftmargin=1.15em,itemsep=1pt,topsep=2pt]
    \item \textbf{Outcome metrics.} \textbf{SL} is normalized cumulative
    target fulfillment, where $100\%$ denotes exact delivery.
    \textbf{Pmax} is the largest normalized positive cumulative
    violation across the six adjacent-bucket discount guardrails.
    \textbf{Cost} is the cumulative predicted GMV-loss attribution of
    selected target-supply candidates. Cost is comparable across
    methods within the same traffic regime, but not directly across
    regimes with different traffic volumes.
    \item \textbf{Process metrics.} \textbf{Rel.\ PS-MAE} is the
post-shift service-level mean absolute error normalized by the value
of \method{} in the same traffic regime. It is reported only for D2
and D4; smaller values indicate better recovery.
\textbf{Dual-price variation (DPV)} measures cumulative movement of
the deployed dual prices across consecutive updates and is used only
as an ablation diagnostic.
    \item \textbf{System metric.} \textbf{Average algorithm-step time
    per batch} is the average batch-level update time on D2, excluding
    the shared request-time ranking pipeline.
\end{itemize}
SL, Pmax, and Cost measure final allocation quality; Rel.\ PS-MAE and
dual trajectories characterize the online process; and update time
determines whether a method can operate within the production feedback
cycle.

\paragraph{Baselines and variants.}
We compare six representative baselines: Static Dual, Projected DG,
Decoupled DG, Lyapunov DPP, Dual-Based PID, and Re-solving OPD.
Re-solving OPD is a solver-based per-batch baseline that searches the
primary dual variable and alternately updates the auxiliary dual
variables. The proposed method is reported as \method{} throughout
the experiments.

Adam and AMSGrad are evaluated as alternative dual-update rules,
whereas Repair, Mirror-$\nu$, and Decay-AMSGrad are treated as
internal design variants. All methods use the same request stream,
target multiplier, candidate budget, and constraint construction.
Hyperparameters are fixed across D1--D4, with no regime-specific
retuning.

\paragraph{Deployment-aware comparison rule.}
The production dual updater is triggered once per minute. We therefore
assess deployment admissibility using three common requirements:
an average update time no greater than $60$ seconds, an SL within
$[99\%,101\%]$, and a Pmax no greater than $10\%$.
Cost is compared only among methods satisfying all three requirements,
because a lower Cost obtained through target under-delivery or
auxiliary-constraint violation does not constitute a valid efficiency
improvement. We report the underlying SL, Pmax, and Cost values for all
methods so that the results can also be interpreted under alternative
operational thresholds.

\subsection{Main Results}
\label{sec:main-results}

\paragraph{Overall multi-constraint comparison.}
Table~\ref{tab:multi-summary-main} compares the complete external
methods across D1--D4 in terms of target fulfillment, auxiliary
feasibility, marketplace cost, and update time. Re-solving OPD is
included as a solver-based quality reference, allowing us to examine
whether the lightweight first-order design sacrifices substantial
allocation quality.

\begin{table*}[t]
\centering
\caption{
Detailed multi-constraint replay across D1--D4. Re-solving OPD is
excluded from deployment-admissible ranking because its mean update
time exceeds the one-minute update interval.
}
\label{tab:multi-summary-main}

\footnotesize
\setlength{\tabcolsep}{0.70pt}
\renewcommand{\arraystretch}{1.04}

\begin{tabular*}{\textwidth}{
@{\extracolsep{\fill}}lrrrrrrrrrrrrr@{}
}
\toprule
\multirow{2}{*}{\textbf{Method}}
& \multicolumn{3}{c}{\textbf{D1}}
& \multicolumn{3}{c}{\textbf{D2}}
& \multicolumn{3}{c}{\textbf{D3}}
& \multicolumn{3}{c}{\textbf{D4}}
& \multirow{2}{*}{\shortstack{\textbf{Avg.}\\\textbf{ms}}} \\
\cmidrule(lr){2-4}
\cmidrule(lr){5-7}
\cmidrule(lr){8-10}
\cmidrule(lr){11-13}
& SL & Pmax & Cost
& SL & Pmax & Cost
& SL & Pmax & Cost
& SL & Pmax & Cost
& \\
\midrule
Static Dual
& 94.80 & 16.8 & 5.97
& 91.31 & 20.2 & 7.48
& 92.66 & 22.1 & 5.85
& 99.70 & 29.8 & 5.37
& 88.7 \\
Projected DG
& 97.35 & 15.8 & 6.00
& 93.86 & 18.8 & 7.52
& 94.28 & 20.9 & 5.87
& 99.36 & 22.8 & 5.37
& 109.4 \\
Decoupled DG
& 95.14 & 16.6 & 5.98
& 91.61 & 19.9 & 7.48
& 92.86 & 21.9 & 5.85
& 99.67 & 28.2 & 5.37
& 127.5 \\
Lyapunov DPP
& 96.94 & 12.9 & 6.01
& 93.68 & 13.1 & 7.53
& 94.16 & 13.4 & 5.87
& 98.04 & 7.1 & 5.37
& 110.1 \\
Dual-Based PID
& 100.96 & 31.7 & 6.72
& 100.41 & 13.1 & 7.93
& 98.69 & 20.0 & 6.09
& 99.90 & 8.8 & 5.51
& 108.4 \\
Re-solving OPD
& 99.51 & 5.8 & 6.09
& 99.27 & 4.8 & 7.66
& 99.21 & 5.6 & 5.96
& 100.05 & 3.6 & 5.41
& 118670.0 \\
\textbf{\method{} (Ours)}
& \textbf{99.99} & \textbf{8.1} & \textbf{6.10}
& \textbf{99.97} & \textbf{4.8} & \textbf{7.68}
& \textbf{100.02} & \textbf{5.6} & \textbf{5.96}
& \textbf{99.99} & \textbf{4.3} & \textbf{5.42}
& \textbf{112.3} \\
\bottomrule
\end{tabular*}

\vspace{0.15em}
\begin{minipage}{\textwidth}
\scriptsize
\emph{Notes.}
Static Dual denotes Static Dual-Price Allocation;
Projected DG denotes Projected Dual Gradient;
Decoupled DG denotes Decoupled Dual-Gradient Learning and Decision;
Lyapunov DPP denotes Lyapunov Drift-Plus-Penalty;
Dual-Based PID denotes Dual-Based Proportional--Integral--Derivative
Control;
Re-solving OPD denotes Re-solving Online Primal--Dual; and
\method{} denotes Residual-Aware Dual Adaptation.
SL and Pmax are in percent. Cost is the cumulative predicted GMV-loss
proxy in millions and is comparable only within the same traffic
regime. Average step time is the batch-level algorithm-update cost on
the full D2 replay, not request-serving latency.
\end{minipage}
\end{table*}

Table~\ref{tab:multi-summary-main} shows that \method{} maintains SL
within $99.97$--$100.02\%$ and Pmax within $4.3\%$--$8.1\%$ under
one fixed configuration. Static Dual, Projected DG, Decoupled DG, and
Lyapunov DPP under-deliver in multiple regimes, whereas Dual-Based PID
incurs larger auxiliary violations.

Re-solving OPD achieves comparable or slightly better endpoint quality
on several datasets, but requires $118.67$ seconds per update,
compared with $112.3$ ms for \method{}. It therefore cannot return a
fresh dual state within the one-minute production cycle. Overall,
\method{} achieves allocation quality comparable to that of re-solving while providing
lightweight updates that satisfy the production-time requirement.

\begin{figure*}[t]
\centering
\includegraphics[width=\textwidth]{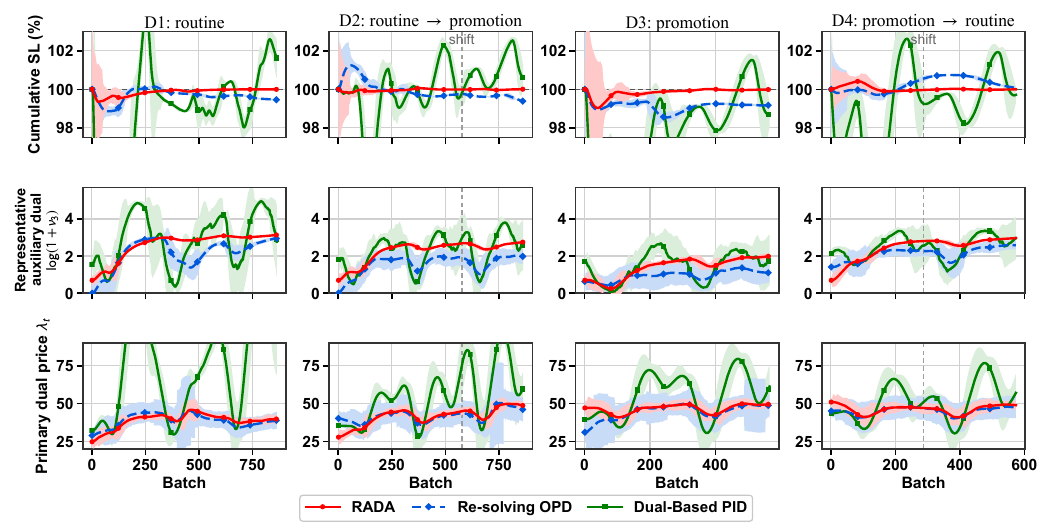}
\caption{
Target tracking and dual-state dynamics across D1--D4. The top row
shows cumulative service level, the middle row shows the log-transformed
representative auxiliary dual state $\log(1+\nu_{3,t})$, and the bottom
row shows the primary dual price $\lambda_t$ for \method{},
Re-solving OPD, and Dual-Based PID. Dashed vertical lines mark the
distribution shifts in D2 and D4. Solid lines show smoothed batch
trajectories, while shaded regions indicate local variability measured
as one rolling standard deviation of the raw batch trajectory, using
windows of 48, 55, and 65 batches for SL, the auxiliary dual, and the
primary dual, respectively. The shaded regions are not confidence
intervals.
}
\Description{
A twelve-panel trajectory grid with four traffic regimes as columns.
The top row shows cumulative service level, the middle row shows a
representative auxiliary dual state on a logarithmic scale, and the
bottom row shows the primary dual price. The proposed method remains
close to the fulfillment target with relatively smooth primary and
auxiliary dual trajectories. Dual-Based PID exhibits larger
oscillations, while Re-solving OPD is comparatively stable but
computationally expensive.
}
\label{fig:d1d4-trajectory-grid}
\end{figure*}

\paragraph{Trajectory-level behavior under traffic shifts.}
The endpoint metrics in Table~\ref{tab:multi-summary-main} do not
characterize how the allocation state evolves within a business cycle.
Figure~\ref{fig:d1d4-trajectory-grid} therefore provides a
complementary process-level comparison across D1--D4. The top row
reports cumulative service level, the middle row shows a representative
auxiliary dual state $\log(1+\nu_{3,t})$, and the bottom row reports the
primary dual price $\lambda_t$. We compare \method{}, Re-solving OPD, and Dual-Based PID,
representing the proposed lightweight method, the solver-based
reference, and the control-based baseline, respectively.

As shown in Figure~\ref{fig:d1d4-trajectory-grid}, \method{}
maintains cumulative fulfillment close to the $100\%$ target across
both stable and transitional traffic. Its primary and representative
auxiliary dual trajectories also exhibit narrower local variability
than those of Dual-Based PID, particularly around the shifts in D2 and
D4. Re-solving OPD produces comparatively stable trajectories, but its
solver latency prevents timely updates within the production batch
interval. The figure therefore complements the endpoint results with
process-level evidence that \method{} combines reliable target tracking
with stable dual-state adaptation. All tabulated metrics are computed
from the original unsmoothed trajectories.

\subsection{Ablation Study}
\label{sec:ablation}

The ablation study answers two questions. First, which updater design
provides the best balance among fulfillment, recovery, auxiliary
feasibility, and computational cost? Second, which components of
\method{} are responsible for its observed behavior?

\paragraph{Efficient updater design.}
Table~\ref{tab:updater-design-ablation} compares the progression from
an unpreconditioned projected dual update to Adam, AMSGrad, and the full
residual-aware update. Min.\ SL and Worst Pmax summarize endpoint
behavior across D1--D4, while Rel.\ PS measures transition recovery on
D2 and D4.

\begin{table}[t]
\centering
\caption{
Comparison of dual-update designs. Min.\ SL and Worst Pmax are computed
across D1--D4. Rel.\ PS is the post-shift MAE normalized by \method{}
within D2 and D4.
}
\label{tab:updater-design-ablation}

\footnotesize
\setlength{\tabcolsep}{2.4pt}
\renewcommand{\arraystretch}{1.05}
\begin{tabular*}{\columnwidth}{
@{\extracolsep{\fill}}lrrrrr@{}
}
\toprule
\textbf{Updater}
& \shortstack{\textbf{Min.}\\\textbf{SL}}
& \shortstack{\textbf{Worst}\\\textbf{Pmax}}
& \shortstack{\textbf{D2}\\\textbf{Rel.\ PS}}
& \shortstack{\textbf{D4}\\\textbf{Rel.\ PS}}
& \textbf{ms} \\
\midrule
Projected DG
& 93.86 & 22.8 & 220.85 & 13.19 & 109.4 \\
Adam update
& 99.72 & 6.3 & 4.23 & 2.09 & 110.8 \\
AMSGrad update
& 99.94 & 8.1 & 1.11 & 1.15 & 110.9 \\
\textbf{\method{} (Ours)}
& \textbf{99.97} & \textbf{8.1}
& \textbf{1.00} & \textbf{1.00} & \textbf{112.3} \\
\bottomrule
\end{tabular*}

\vspace{0.15em}
\parbox{\columnwidth}{
\scriptsize
\emph{Notes.}
Adam and AMSGrad are alternative update rules within the same
dual-learning framework rather than independent external allocation
methods.
}
\end{table}

Table~\ref{tab:updater-design-ablation} shows that adaptive
preconditioning substantially improves transition recovery over
Projected DG. AMSGrad max-memory further reduces Rel.\ PS from $4.23$
to $1.11$ on D2 and from $2.09$ to $1.15$ on D4. Adding the
residual-aware correction reduces both values to $1.00$ while
increasing update time by only $1.3\%$ relative to AMSGrad. The
improvement therefore cannot be attributed to adaptive
preconditioning alone.

\paragraph{Component ablation.}
We next examine the three core algorithmic components of \method{}:
horizon-aware residual correction, AMSGrad max-memory, and group-wise
scaling. Each variant removes one component while keeping the replay
data, target, constraints, and remaining configuration fixed.
Table~\ref{tab:component-ablation-compact} reports changes relative to
the full method on D2-600K.

\begin{table}[t]
\centering
\caption{
Component ablation on D2-600K. Changes are relative to full
\method{}. Positive $\Delta$Pmax and $\Delta$PS-MAE indicate
degradation.
}
\label{tab:component-ablation-compact}

\footnotesize
\setlength{\tabcolsep}{1.1pt}
\renewcommand{\arraystretch}{1.05}
\begin{tabular*}{\columnwidth}{
@{\extracolsep{\fill}}lrrrrr@{}
}
\toprule
\textbf{Variant}
& $\Delta$SL
& $\Delta$Pmax
& $\Delta$PS-MAE
& $\Delta$Cost
& $\Delta$DPV \\
& bp & pt & \% & \% & \\
\midrule
\method{}
& 0 & 0 & 0 & 0 & 0 \\
w/o residual correction
& -64.48 & -0.29 & +165.1 & -0.21 & +3.07 \\
w/o max-memory
& -6.27 & -7.50 & +16.5 & +2.32 & +1256.70 \\
w/o group-wise scaling
& -1.19 & -17.83 & +119.4 & +6.63 & +106.51 \\
\bottomrule
\end{tabular*}

\vspace{0.15em}
\parbox{\columnwidth}{
\scriptsize
\emph{Notes.}
The D2-600K controlled replay has a different absolute Pmax scale from
the full D2 replay and is used only for within-table comparison.
}
\end{table}

The results in Table~\ref{tab:component-ablation-compact} show that
the three components play complementary roles. Removing residual
correction decreases SL by $64.48$ bp and increases PS-MAE by
$165.1\%$, confirming its role in target recovery. Removing
max-memory increases DPV by $1256.70$, demonstrating its role in
stabilizing dual updates. Removing group-wise scaling increases
PS-MAE by $119.4\%$ and Cost by $6.63\%$, indicating that separate
scaling is important for coordinating the primary and auxiliary dual
updates.

\subsection{Sensitivity Analysis}
\label{sec:sensitivity}

We evaluate sensitivity on the contiguous D2-600K segment with one
primary constraint and six discount-monotonicity guardrails. We vary one
factor at a time while holding the remaining configuration fixed. These
deterministic replay results characterize the tested operating region;
they do not provide confidence intervals or convergence-rate estimates.
Table~\ref{tab:sensitivity-summary-main} reports one primary diagnostic
for each factor.

\begin{table}[t]
\centering
\caption{
Key sensitivity results on D2-600K.
}
\label{tab:sensitivity-summary-main}

\footnotesize
\setlength{\tabcolsep}{1.8pt}
\renewcommand{\arraystretch}{1.08}
\begin{tabular*}{\columnwidth}{
@{\extracolsep{\fill}}lccc@{}
}
\toprule
\textbf{Factor}
& \textbf{Tested}
& \textbf{Selected}
& \textbf{Primary result} \\
\midrule
Residual weight $w$
& $0$--$2$
& $1$
& PS-MAE $-62.3\%$ \\
Primary LR $\eta_\lambda$
& $3$--$15$
& $7.58$
& DPV: 351--1467 \\
Auxiliary LR $\eta_\nu$
& $.3$--$3$
& $1$
& Pmax: 45.49--101.60\% \\
Price slope
& $.90$--$.99$
& $.95$
& SL error: 4.53--5.07 bp \\
\bottomrule
\end{tabular*}
\end{table}

Table~\ref{tab:sensitivity-summary-main} shows that residual weight
primarily controls target recovery, the primary learning rate governs
dual stability, the auxiliary learning rate affects auxiliary
feasibility, and price slope has only a mild effect on primary
fulfillment. These results indicate that \method{} operates within a
reasonably broad parameter region rather than relying on one isolated
configuration.

\subsection{Online A/B Test}
\label{sec:online-prod}

We conducted a traffic-level randomized A/B test comparing \method{}
with the incumbent Dual-Based PID system under the same real-time
serving and update pipeline. The experiment ran for 14 days, with
eligible search traffic randomly split in a $50/50$ ratio between the
control arm, which used Dual-Based PID, and the treatment arm, which
used \method{}.

We report the target-supply paid-order share, defined as the proportion
of paid orders contributed by target-supply items among all paid orders
generated by the eligible experiment traffic. Relative to the control
arm, \method{} increased the target-supply paid-order share by
$12.7\%$ and overall search GMV by $0.13\%$. The GMV lift was
statistically significant under the platform's internal A/B testing
protocol.

The positive lift in overall search GMV is consistent with the intended
traffic-reallocation mechanism. The target pool contains products with
high estimated growth potential and high burst coefficients that may
remain under-exposed under a ranking policy dominated by historical
performance. Rather than uniformly boosting all target products, \method{}
prioritizes interventions with low predicted opportunity cost. The
additional paid orders and GMV generated by previously under-exposed
high-potential products can offset the transaction-value loss caused by
displaced traffic, producing a positive net effect on overall search
GMV. The randomized experiment establishes this net marketplace effect,
although it does not separately identify demand expansion, item
substitution, and cross-item cannibalization.

Following the controlled online experiment, the system has remained
deployed in production for nine months and has supported multiple
traffic-allocation campaigns across different business cycles, providing
evidence of sustained production viability at scale. Detailed serving,
monitoring, fallback, and architecture designs are provided in
Appendix~\ref{app:production-workflow}.

\section{Conclusion}
\label{sec}

We studied drift-adaptive online traffic allocation for large-scale
e-commerce ranking. The proposed formulation combines a supply-oriented
service-level target with long-term discount-monotonicity constraints,
making the business objective explicit rather than treating traffic
steering as an unconstrained ranking adjustment. Under the canonical
stochastic specialization, the base dual learner admits
$O(\sqrt{T})$ expected signed-regret and endpoint-violation bounds. The
residual-aware extension preserves sublinear guarantees when the
expected total correction magnitude $\mathbb{E}[W_T]$ is $o(T)$, and
retains the $O(\sqrt{T})$ rates when
$\mathbb{E}[W_T]=O(\sqrt{T})$.

Across routine, promotional, and transition traffic, \method{} provides
a favorable balance among target fulfillment, predicted marketplace
cost, auxiliary business constraints, and dual stability. In a 14-day
randomized production A/B test on Taobao, \method{} achieved a $12.7\%$
relative increase in the target-supply paid-order share and a
statistically significant $0.13\%$ increase in overall search GMV.
Following the experiment, the system remained deployed in production
for nine months and supported multiple traffic-allocation campaigns
across different business cycles, further validating its sustained
production viability.

This work also clarifies the role of cost in industrial traffic
allocation. Lower raw Cost alone is not a sufficient decision rule: a
controller can reduce apparent marketplace loss by under-delivering the
target or by ignoring long-term business constraints. The practical
criterion is therefore a constrained trade-off among service-level
fulfillment, monotonicity residuals, post-shift recovery, runtime, and
Cost. The offline replay demonstrates that the proposed method reaches
the target while maintaining the monitored auxiliary constraints and
stable dual adaptation, while the randomized online A/B test validates
its resulting marketplace impact.

Future work will study finer-grained item-request interventions and
improved listwise cost attribution while preserving the lightweight
request-time scoring interface.

\begin{acks}
This work was supported by the Zhejiang Provincial Natural Science Foundation of China under Grant LQN25F020013.
\end{acks}
\bibliographystyle{ACM-Reference-Format}
\bibliography{software}
\appendix

\section{Production Workflow}
\label{app:production-workflow}

\begin{figure}[H]
    \centering
    \includegraphics[
        width=\columnwidth,
        keepaspectratio
    ]{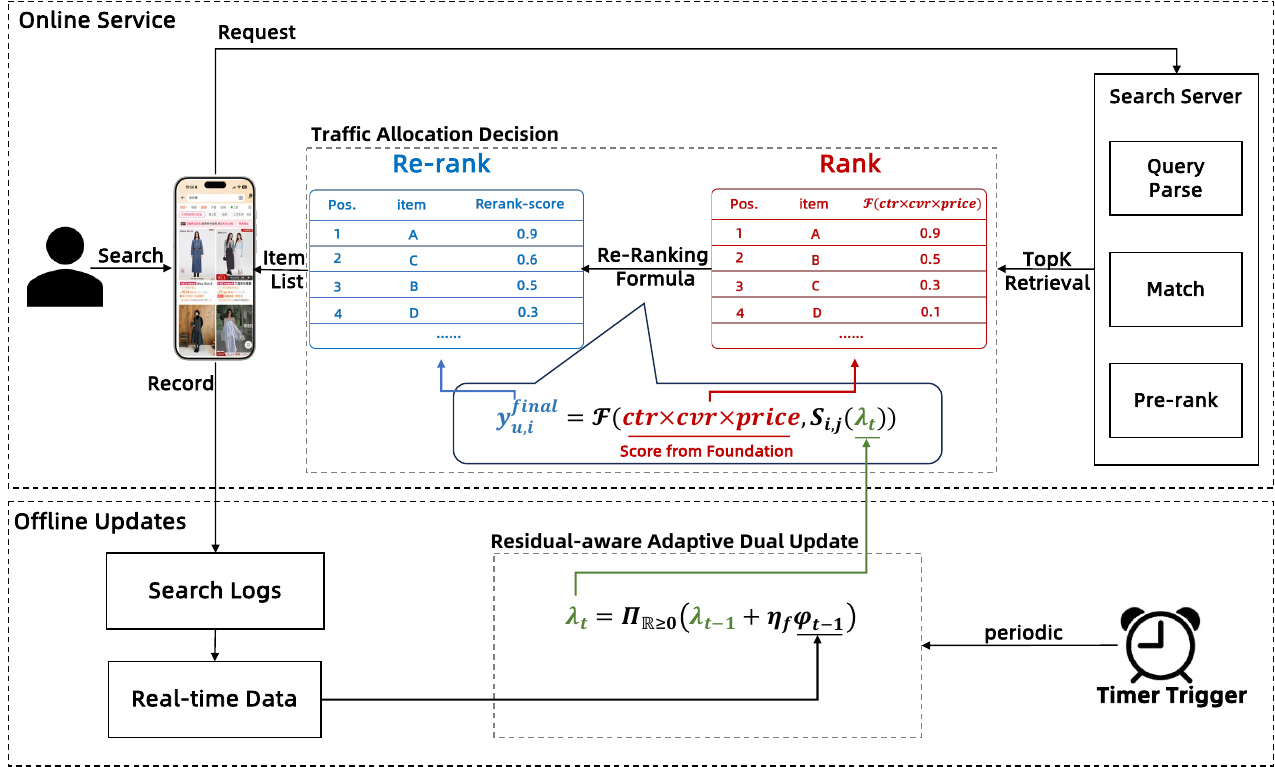}
    \caption{
    Integration of constraint-aware re-ranking into the online search
    stack. Base scores are adjusted using the latest deployed dual
    parameters before the final item ordering is returned.
    }
    \Description{
    A search request passes through query parsing, candidate matching,
    pre-ranking, production ranking, and constraint-aware re-ranking.
    The latest dual parameters adjust the base scores to produce the
    final item ordering.
    }
    \label{fig:serving-workflow-app}
\end{figure}

Figure~\ref{fig:serving-workflow-app} illustrates the integration of
constraint-aware allocation into the online search stack.
\paragraph{Online serving.}
The search server performs query parsing, candidate matching,
pre-ranking, and production ranking. The resulting base scores are
adjusted using the latest deployed dual parameters and constraint
features according to Equation~\eqref{eq:serving-score}. Candidates are
then reordered by the adjusted scores and returned to the user.

The deployed parameters remain fixed within each update interval.
Therefore, online re-ranking requires only score adjustment and sorting,
without additional model inference or a per-request optimization solver.
The item scores and ordering shown in the figure are illustrative.

\paragraph{Parameter update and monitoring.}
Serving logs are asynchronously aggregated into batch-level constraint
statistics. A periodic trigger invokes the dual-update service, which
combines the latest statistics with the previous dual state and computes
the parameters for the next update interval. The updated snapshot is
published through a message bus and consumed by the online re-ranking
service.

All aggregation and parameter-update operations remain outside the
latency-sensitive request path. If an update is delayed or fails, the
online service continues to use the latest valid snapshot and can fall
back to the original ranking scores.

The integrated search system has operated in production for nine months
with a mean per-request end-to-end search-serving latency of 50~ms. This
value measures the complete search-serving path rather than the
incremental latency introduced by \method{}. The offline algorithm-step
time measures the asynchronous batch-level update and is therefore
excluded from request-serving latency.
\section{Proofs of Theoretical Guarantees}
\label{app:rada-proof}

We prove Theorems~\ref{thm:base-dual-main} and
\ref{thm:rada-main} for the canonical online packing specialization.
The result isolates the dual-learning mechanism; it does not
automatically cover signed auxiliary coefficients, non-i.i.d.\ traffic,
or the coordinate-specific production hyperparameters.

The production formulation uses projected ascent on positive
constraint-violation residuals. In this appendix, we use the equivalent
projected-descent convention. The residual-aware correction is mapped
with the same sign conversion. Since all transfer terms depend only on
$|\rho_t|$, the sign convention does not change $W_T$ or the stated
bounds.

\subsection{Canonical model and notation}

Let $\boldsymbol d\in\mathbb R_{>0}^{m}$ be a fixed capacity-rate
vector, and define
\[
d_{\min}=\min_k d_k,
\qquad
d_{\max}=\|\boldsymbol d\|_\infty.
\]
At round $t$, the bounded arrival
$(r_t,\boldsymbol a_t)$ is i.i.d., with
$0\le r_t\le\bar r$ and
$\boldsymbol a_t\in[0,\bar a]^m$.
Let $\mathcal F_t$ contain the arrivals, decisions, feedback, and
internal algorithmic randomness observed through round $t$.
The dual price
$\boldsymbol p_t\in[0,\Lambda]^m$ is
$\mathcal F_{t-1}$-measurable, and the current arrival is independent
of $\mathcal F_{t-1}$. The threshold decision is
\begin{equation}
x_t
=
\mathbf 1
\left\{
r_t>\boldsymbol a_t^\top\boldsymbol p_t
\right\}.
\label{eq:app-threshold}
\end{equation}
The strict inequality only specifies tie-breaking. When
$r_t=\boldsymbol a_t^\top\boldsymbol p_t$, either binary decision gives
the same one-round dual value.

For the realized sequence, define
\begin{equation}
\operatorname{OPT}_T
=
\max_{\boldsymbol x\in[0,1]^T}
\left\{
\sum_{t=1}^{T}r_tx_t:
\sum_{t=1}^{T}\boldsymbol a_tx_t
\le T\boldsymbol d
\right\}.
\label{eq:app-primal}
\end{equation}
Its dual objective is
\begin{equation}
L_T(\boldsymbol p)
=
T\boldsymbol d^\top\boldsymbol p
+
\sum_{t=1}^{T}
\left(
r_t-\boldsymbol a_t^\top\boldsymbol p
\right)_+,
\qquad
\boldsymbol p\ge\boldsymbol0.
\label{eq:app-sample-dual}
\end{equation}
Strong duality holds. If the sample-dual optimizer is not unique, let
$\boldsymbol p_T^\star$ be the unique minimum-Euclidean-norm optimizer
among all sample-dual optimal solutions. Since
$L_T(\boldsymbol p)$ is continuous in $\boldsymbol p$ and measurable
in the realized sequence, this deterministic tie-breaking rule gives
an $\mathcal F_T$-measurable optimizer.

Moreover,
\begin{equation}
\|\boldsymbol p_T^\star\|_2
\le
P
:=
\frac{\bar r}{d_{\min}},
\label{eq:app-dual-radius}
\end{equation}
because
\[
L_T(\boldsymbol p_T^\star)
\le
L_T(\boldsymbol0)
\le
T\bar r
\]
and, for every $\boldsymbol p\ge\boldsymbol0$,
\[
L_T(\boldsymbol p)
\ge
T\boldsymbol d^\top\boldsymbol p
\ge
Td_{\min}\|\boldsymbol p\|_1.
\]

Let
\[
\operatorname{REW}_T
=
\sum_{t=1}^{T}r_tx_t,
\qquad
\operatorname{Reg}_T
=
\mathbb E
\left[
\operatorname{OPT}_T-\operatorname{REW}_T
\right].
\]
Define
\[
\boldsymbol z_T
=
\sum_{t=1}^{T}\boldsymbol a_tx_t
-
T\boldsymbol d.
\]
The endpoint cumulative overflow is
\begin{equation}
V_T
=
\left\|
[\boldsymbol z_T]_+
\right\|_2.
\label{eq:app-endpoint-violation}
\end{equation}
When $V_T>0$, set
\[
\boldsymbol s_T
=
\frac{[\boldsymbol z_T]_+}{V_T};
\]
otherwise set $\boldsymbol s_T=\boldsymbol0$. Then
$\boldsymbol s_T$ is $\mathcal F_T$-measurable and satisfies
\[
0\le s_{T,k}\le1,
\qquad
\|\boldsymbol s_T\|_2\le1,
\qquad
\boldsymbol s_T^\top\boldsymbol z_T=V_T.
\]

The raw and residual-aware gradients are
\begin{equation}
\boldsymbol g_t
=
\boldsymbol d-\boldsymbol a_tx_t,
\qquad
\widetilde{\boldsymbol g}_t
=
\boldsymbol g_t+\rho_t\boldsymbol e_\lambda,
\qquad
W_T=\sum_{t=1}^{T}|\rho_t|.
\label{eq:app-correction-gradient}
\end{equation}
The correction $\rho_t$ is $\mathcal F_t$-measurable: it is computed
after the current decision and affects only
$\boldsymbol p_{t+1}$. Thus, $\boldsymbol p_t$ remains
$\mathcal F_{t-1}$-measurable.

Throughout the pathwise analysis, assume that there exists a
deterministic, horizon-independent constant $G<\infty$ such that
\[
\|\widetilde{\boldsymbol g}_t\|_\infty
\le
G
\]
almost surely for all $t$. This bound is uniform over realized
algorithm trajectories and is independent of the comparator used in
the analysis.

\subsection{Pathwise first-order bound}

For analysis, use the shared-parameter, decaying-step specialization
$\alpha_t=\alpha/\sqrt t$, where
$0\le\beta_1,\beta_2<1$, $\alpha>0$, and $\varepsilon>0$.
Initialize
\[
\boldsymbol m_0
=
\boldsymbol v_0
=
\bar{\boldsymbol v}_0
=
\boldsymbol0,
\qquad
\boldsymbol p_1\in[0,\Lambda]^m.
\]
The recursion is
\begin{align}
\boldsymbol m_t
&=
\beta_1\boldsymbol m_{t-1}
+
(1-\beta_1)\widetilde{\boldsymbol g}_t,
\notag\\
\boldsymbol v_t
&=
\beta_2\boldsymbol v_{t-1}
+
(1-\beta_2)
\widetilde{\boldsymbol g}_t^{\odot2},
\qquad
\bar{\boldsymbol v}_t
=
\max\{
\bar{\boldsymbol v}_{t-1},
\boldsymbol v_t
\},
\notag\\
\widehat{\boldsymbol m}_t
&=
\frac{\boldsymbol m_t}{1-\beta_1^t},
\qquad
\widehat{\boldsymbol v}_t
=
\frac{\bar{\boldsymbol v}_t}{1-\beta_2^t},
\label{eq:app-moments}\\
\boldsymbol p_{t+1}
&=
\Pi_{[0,\Lambda]^m}
\left[
\boldsymbol p_t
-
\alpha_t
\frac{
\widehat{\boldsymbol m}_t
}{
\sqrt{\widehat{\boldsymbol v}_t}+\varepsilon
}
\right].
\label{eq:app-update}
\end{align}
All vector powers, roots, divisions, and maxima are coordinatewise.

\begin{lemma}[Pathwise first-order control]
\label{lem:app-pathwise}
If
$\|\widetilde{\boldsymbol g}_t\|_\infty\le G$, then, for every realized
sequence satisfying the stated assumptions, the following inequality
holds simultaneously for every
$\boldsymbol p\in[0,\Lambda]^m$:
\begin{equation}
\sum_{t=1}^{T}
\left\langle
\widetilde{\boldsymbol g}_t,
\boldsymbol p_t-\boldsymbol p
\right\rangle
\le
B_T(G),
\label{eq:app-pathwise-bound}
\end{equation}
where
\begin{equation}
\begin{aligned}
B_T(G)
={}&
m\left[
\frac{\Lambda^2(G+\varepsilon)}{2\alpha}
+
\frac{
\alpha G^2(1+3\beta_1)
}{
\varepsilon(1-\beta_1)
}
\right]\sqrt T
\\
&+
\frac{
2m\beta_1G\Lambda
}{
1-\beta_1
}.
\end{aligned}
\label{eq:app-bt}
\end{equation}
\end{lemma}

\begin{proof}
Let
\[
D_t
=
\operatorname{diag}
\left(
\sqrt{\widehat{\boldsymbol v}_t}
+
\varepsilon\boldsymbol1
\right).
\]
Because $[0,\Lambda]^m$ is an axis-aligned box and $D_t$ is positive
diagonal, Euclidean projection and $D_t$-weighted projection onto the
box coincide with the same coordinatewise clipping operator. Hence the
weighted projection inequality gives
\begin{align}
\left\langle
\widehat{\boldsymbol m}_t,
\boldsymbol p_t-\boldsymbol p
\right\rangle
\le{}&
\frac{
\|\boldsymbol p_t-\boldsymbol p\|_{D_t}^2
-
\|\boldsymbol p_{t+1}-\boldsymbol p\|_{D_t}^2
}{2\alpha_t}
\notag\\
&+
\frac{\alpha_t}{2}
\|\widehat{\boldsymbol m}_t\|_{D_t^{-1}}^2.
\label{eq:app-projection}
\end{align}

We first record bounds on the bias-corrected moments. By zero
initialization,
\[
\|\boldsymbol m_t\|_\infty
\le
(1-\beta_1)
\sum_{j=1}^{t}
\beta_1^{t-j}
\|\widetilde{\boldsymbol g}_j\|_\infty
\le
G(1-\beta_1^t),
\]
and therefore
\[
\|\widehat{\boldsymbol m}_t\|_\infty
\le
G.
\]
Similarly,
\[
v_{t,k}
\le
G^2(1-\beta_2^t).
\]
For every $s\le t$,
\[
v_{s,k}
\le
G^2(1-\beta_2^s)
\le
G^2(1-\beta_2^t),
\]
so
\[
\bar v_{t,k}
\le
G^2(1-\beta_2^t),
\qquad
\widehat v_{t,k}
\le
G^2.
\]

Let
\[
H_t
=
\frac{D_t}{\alpha_t}.
\]
The distance sum satisfies the exact identity
\begin{align*}
&\sum_{t=1}^{T}
\frac{
\|\boldsymbol p_t-\boldsymbol p\|_{D_t}^2
-
\|\boldsymbol p_{t+1}-\boldsymbol p\|_{D_t}^2
}{2\alpha_t}
\\
&\quad=
\frac12
\|\boldsymbol p_1-\boldsymbol p\|_{H_1}^2
+
\frac12
\sum_{t=2}^{T}
\|\boldsymbol p_t-\boldsymbol p\|_{H_t-H_{t-1}}^2
\\
&\qquad
-
\frac12
\|\boldsymbol p_{T+1}-\boldsymbol p\|_{H_T}^2.
\end{align*}
For coordinate $k$,
\[
H_{t,k}
=
\frac1\alpha
\left[
\sqrt{
\bar v_{t,k}
\frac{t}{1-\beta_2^t}
}
+
\varepsilon\sqrt t
\right].
\]
The sequence $\bar v_{t,k}$ is nondecreasing. Moreover,
\[
\frac{1-\beta_2^t}{t}
=
(1-\beta_2)
\frac1t
\sum_{j=0}^{t-1}\beta_2^j
\]
is nonincreasing because it is a positive multiple of the prefix
average of a nonincreasing sequence. Thus,
$t/(1-\beta_2^t)$ is nondecreasing, and so is $H_{t,k}$.

Consequently, $H_t-H_{t-1}$ is positive semidefinite. The preceding
identity remains valid when some diagonal increments are zero; such
coordinates contribute zero. Using
$|p_{t,k}-p_k|\le\Lambda$, dropping the final nonpositive term, and
using $\widehat v_{T,k}\le G^2$ gives
\begin{align}
&\sum_{t=1}^{T}
\frac{
\|\boldsymbol p_t-\boldsymbol p\|_{D_t}^2
-
\|\boldsymbol p_{t+1}-\boldsymbol p\|_{D_t}^2
}{2\alpha_t}
\notag\\
&\quad\le
\frac{\Lambda^2}{2}
\sum_{k=1}^{m}H_{T,k}
\notag\\
&\quad\le
\frac{
m\Lambda^2(G+\varepsilon)
}{
2\alpha
}\sqrt T.
\label{eq:app-coefficient-difference}
\end{align}

We next control the discrepancy between the current gradient and the
bias-corrected momentum. Define
\[
\boldsymbol e_t
=
\widetilde{\boldsymbol g}_t
-
\widehat{\boldsymbol m}_t,
\qquad
\boldsymbol E_t
=
\sum_{s=1}^{t}\boldsymbol e_s.
\]
Expanding the first-moment recursion gives
\[
\boldsymbol m_s
=
(1-\beta_1)
\sum_{j=1}^{s}
\beta_1^{s-j}
\widetilde{\boldsymbol g}_j.
\]
Exchanging the order of summation yields
\[
\sum_{s=1}^{t}
\left(
\widetilde{\boldsymbol g}_s-\boldsymbol m_s
\right)
=
\sum_{j=1}^{t}
\beta_1^{t-j+1}
\widetilde{\boldsymbol g}_j,
\]
and hence
\[
\left\|
\sum_{s=1}^{t}
\left(
\widetilde{\boldsymbol g}_s-\boldsymbol m_s
\right)
\right\|_\infty
\le
\frac{\beta_1G}{1-\beta_1}.
\]
Bias correction gives
\[
\boldsymbol m_s-\widehat{\boldsymbol m}_s
=
-
\frac{\beta_1^s}{1-\beta_1^s}
\boldsymbol m_s,
\]
so
\[
\|\boldsymbol m_s-\widehat{\boldsymbol m}_s\|_\infty
\le
G\beta_1^s.
\]
Therefore,
\[
\left\|
\sum_{s=1}^{t}
\left(
\boldsymbol m_s-\widehat{\boldsymbol m}_s
\right)
\right\|_\infty
\le
\frac{\beta_1G}{1-\beta_1},
\]
and thus
\[
\|\boldsymbol E_t\|_\infty
\le
\frac{2\beta_1G}{1-\beta_1}.
\]

Let
$\boldsymbol q_t=\boldsymbol p_t-\boldsymbol p$.
Discrete summation by parts gives
\begin{align*}
\sum_{t=1}^{T}
\langle
\boldsymbol e_t,
\boldsymbol q_t
\rangle
={}&
\langle
\boldsymbol E_T,
\boldsymbol q_T
\rangle
\\
&+
\sum_{t=1}^{T-1}
\left\langle
\boldsymbol E_t,
\boldsymbol q_t-\boldsymbol q_{t+1}
\right\rangle.
\end{align*}
Since
$\|\boldsymbol q_T\|_1\le m\Lambda$,
\[
\langle
\boldsymbol E_T,
\boldsymbol q_T
\rangle
\le
\frac{
2m\beta_1G\Lambda
}{
1-\beta_1
}.
\]
Coordinatewise clipping cannot increase the distance from the already
feasible point $\boldsymbol p_t$, so
\[
\|\boldsymbol p_{t+1}-\boldsymbol p_t\|_1
\le
\alpha_t
\|D_t^{-1}\widehat{\boldsymbol m}_t\|_1
\le
\frac{m\alpha_tG}{\varepsilon}.
\]
Using
\[
\sum_{t=1}^{T}\alpha_t
=
\alpha
\sum_{t=1}^{T}\frac1{\sqrt t}
\le
2\alpha\sqrt T,
\]
we obtain
\[
\sum_{t=1}^{T}
\left\langle
\widetilde{\boldsymbol g}_t-
\widehat{\boldsymbol m}_t,
\boldsymbol p_t-\boldsymbol p
\right\rangle
\le
\frac{
4m\alpha\beta_1G^2
}{
\varepsilon(1-\beta_1)
}\sqrt T
+
\frac{
2m\beta_1G\Lambda
}{
1-\beta_1
}.
\]
Finally,
\[
\frac12
\sum_{t=1}^{T}
\alpha_t
\|\widehat{\boldsymbol m}_t\|_{D_t^{-1}}^2
\le
\frac{mG^2}{2\varepsilon}
\sum_{t=1}^{T}\alpha_t
\le
\frac{m\alpha G^2}{\varepsilon}\sqrt T.
\]
Combining the last two displays gives
\begin{align}
&\sum_{t=1}^{T}
\left\langle
\widetilde{\boldsymbol g}_t-
\widehat{\boldsymbol m}_t,
\boldsymbol p_t-\boldsymbol p
\right\rangle
+
\frac12
\sum_{t=1}^{T}
\alpha_t
\|\widehat{\boldsymbol m}_t\|_{D_t^{-1}}^2
\notag\\
&\quad\le
\frac{
m\alpha G^2(1+3\beta_1)
}{
\varepsilon(1-\beta_1)
}\sqrt T
+
\frac{
2m\beta_1G\Lambda
}{
1-\beta_1
}.
\label{eq:app-momentum-bound}
\end{align}

Since
\[
\widetilde{\boldsymbol g}_t
=
\widehat{\boldsymbol m}_t
+
\left(
\widetilde{\boldsymbol g}_t-
\widehat{\boldsymbol m}_t
\right),
\]
summing \eqref{eq:app-projection} and applying
\eqref{eq:app-coefficient-difference} and
\eqref{eq:app-momentum-bound} proves the claim.
\end{proof}

Because
$\boldsymbol g_t
=
\widetilde{\boldsymbol g}_t
-\rho_t\boldsymbol e_\lambda$
and all dual coordinates lie in $[0,\Lambda]$,
\begin{equation}
\sum_{t=1}^{T}
\left\langle
\boldsymbol g_t,
\boldsymbol p_t-\boldsymbol p
\right\rangle
\le
B_T(G)+\Lambda W_T
=:
C_T
\label{eq:app-raw-bound}
\end{equation}
simultaneously for every
$\boldsymbol p\in[0,\Lambda]^m$.

\subsection{Regret and endpoint violation}

Define
\begin{equation}
\ell_t(\boldsymbol p)
=
\boldsymbol d^\top\boldsymbol p
+
\left(
r_t-\boldsymbol a_t^\top\boldsymbol p
\right)_+,
\qquad
\ell(\boldsymbol p)
=
\mathbb E[\ell_t(\boldsymbol p)].
\label{eq:app-population-loss}
\end{equation}
The i.i.d.\ assumption ensures that $\ell$ does not depend on $t$.
For every fixed $\boldsymbol p\ge\boldsymbol0$, weak duality gives
\[
\operatorname{OPT}_T
\le
\sum_{t=1}^{T}\ell_t(\boldsymbol p)
\]
pathwise. Taking expectations and then the infimum over fixed
comparators gives
\[
\mathbb E[\operatorname{OPT}_T]
\le
T
\inf_{\boldsymbol p\ge\boldsymbol0}
\ell(\boldsymbol p).
\]
On the other hand, predictability and independence imply
\[
\mathbb E
\left[
\ell_t(\boldsymbol p_t)
\mid
\mathcal F_{t-1}
\right]
=
\ell(\boldsymbol p_t)
\ge
\inf_{\boldsymbol p\ge\boldsymbol0}
\ell(\boldsymbol p).
\]
Summing over $t$ gives
\begin{equation}
\mathbb E
\left[
\operatorname{OPT}_T
-
\sum_{t=1}^{T}\ell_t(\boldsymbol p_t)
\right]
\le0.
\label{eq:app-population-comparison}
\end{equation}

The threshold rule also gives
\begin{equation}
\ell_t(\boldsymbol p_t)
=
r_tx_t+
\boldsymbol p_t^\top\boldsymbol g_t.
\label{eq:app-threshold-identity}
\end{equation}
Applying~\eqref{eq:app-raw-bound} with
$\boldsymbol p=\boldsymbol0$ therefore yields
\begin{equation}
\operatorname{Reg}_T
\le
B_T(G)+\Lambda\,\mathbb E[W_T].
\label{eq:app-regret-upper}
\end{equation}

For every fixed
$\boldsymbol p\ge\boldsymbol0$,
\[
r_tx_t
\le
\ell_t(\boldsymbol p)
-
\boldsymbol p^\top\boldsymbol g_t.
\]
Applying this inequality with
$\boldsymbol p=\boldsymbol p_T^\star$, summing over $t$, and using
strong duality gives
\[
\operatorname{OPT}_T-\operatorname{REW}_T
\ge
-
(\boldsymbol p_T^\star)^\top\boldsymbol z_T.
\]
Since
$\boldsymbol p_T^\star\ge\boldsymbol0$,
\[
(\boldsymbol p_T^\star)^\top\boldsymbol z_T
\le
(\boldsymbol p_T^\star)^\top[\boldsymbol z_T]_+
\le
\|\boldsymbol p_T^\star\|_2V_T
\le
PV_T.
\]
Hence
\begin{equation}
\operatorname{OPT}_T-\operatorname{REW}_T
\ge
-PV_T.
\label{eq:app-gap-lower}
\end{equation}

Choose the realized-sequence-dependent comparator
\[
\boldsymbol p
=
\boldsymbol p_T^\star+\xi\boldsymbol s_T,
\qquad
\xi>0.
\]
Both $\boldsymbol p_T^\star$ and
$\boldsymbol s_T$ are $\mathcal F_T$-measurable. If
$\Lambda\ge P+\xi$, then
\[
0
\le
p_{T,k}^\star+\xi s_{T,k}
\le
P+\xi
\le
\Lambda,
\]
so this comparator belongs to $[0,\Lambda]^m$ almost surely.

The inequality \eqref{eq:app-raw-bound} holds pathwise and
simultaneously for every comparator in the box. It therefore remains
valid after this pointwise substitution:
\[
\sum_{t=1}^{T}
\boldsymbol p_t^\top\boldsymbol g_t
\le
C_T
+
\boldsymbol p^\top
\sum_{t=1}^{T}\boldsymbol g_t.
\]
Combining this inequality with
\eqref{eq:app-population-comparison} and
\eqref{eq:app-threshold-identity} gives
\[
\operatorname{Reg}_T
\le
\mathbb E[C_T]
+
\mathbb E
\left[
\boldsymbol p^\top
\sum_{t=1}^{T}\boldsymbol g_t
\right].
\]
Because
$\sum_t\boldsymbol g_t=-\boldsymbol z_T$,
\begin{align*}
\boldsymbol p^\top
\sum_{t=1}^{T}\boldsymbol g_t
&=
-
(\boldsymbol p_T^\star)^\top\boldsymbol z_T
-
\xi\boldsymbol s_T^\top\boldsymbol z_T
\\
&=
-
(\boldsymbol p_T^\star)^\top\boldsymbol z_T
-
\xi V_T
\\
&\le
\operatorname{OPT}_T-\operatorname{REW}_T
-
\xi V_T.
\end{align*}
Substituting this bound and cancelling
$\operatorname{Reg}_T
=
\mathbb E[
\operatorname{OPT}_T-\operatorname{REW}_T
]$
from both sides yields
\begin{equation}
\mathbb E[V_T]
\le
\frac{
B_T(G)+\Lambda\,\mathbb E[W_T]
}{\xi}.
\label{eq:app-violation}
\end{equation}

Combining~\eqref{eq:app-gap-lower} and
\eqref{eq:app-violation} yields
\begin{equation}
-\frac{P}{\xi}
\left[
B_T(G)+\Lambda\,\mathbb E[W_T]
\right]
\le
\operatorname{Reg}_T
\le
B_T(G)+\Lambda\,\mathbb E[W_T].
\label{eq:app-two-sided}
\end{equation}
Equations~\eqref{eq:app-violation} and
\eqref{eq:app-two-sided} prove
Theorem~\ref{thm:rada-main}; setting
$\rho_t=0$ proves
Theorem~\ref{thm:base-dual-main}.

If
$m$, $\Lambda$, $G$, $\alpha$, $\varepsilon^{-1}$,
$(1-\beta_1)^{-1}$, $\xi^{-1}$, and $P$ are independent of $T$, then
$B_T(G)=O(\sqrt T)$. Consequently, if
$\mathbb E[W_T]=o(T)$, expected signed regret and endpoint violation
are sublinear. If
$\mathbb E[W_T]=O(\sqrt T)$, both are $O(\sqrt T)$.

For the clipped correction in the main text, if
$q_t\le\bar q$ and
$\sup_t|w_t|\le\bar w$, then
\[
|\rho_t|
\le
\gamma\bar q|w_t|
\le
\gamma\bar q\bar w.
\]
Since
\[
\|\boldsymbol g_t\|_\infty
=
\|\boldsymbol d-\boldsymbol a_tx_t\|_\infty
\le
\max\{d_{\max},\bar a\},
\]
the corrected gradient admits the comparator-independent bound
\[
\|\widetilde{\boldsymbol g}_t\|_\infty
\le
\max\{d_{\max},\bar a\}
+
\gamma\bar q\bar w.
\]
Moreover,
\[
W_T
\le
\gamma\bar q
\sum_{t=1}^{T}|w_t|.
\]
Thus,
$w_t=w_0/\sqrt T$ or
$w_t=w_0/\sqrt t$ gives
$W_T=O(\sqrt T)$. A constant clipping-only weight requires an
additional stability or total-correction-magnitude condition.

\end{document}